\documentclass[10pt,twocolumn,letterpaper]{article}
\usepackage[pagenumbers]{cvpr}
\usepackage[T1,OT1]{fontenc} 
\usepackage{algorithm,algpseudocode,fvextra}

\usepackage{cuted} 

\usepackage{currfile} 

\usepackage{caption} 

\usepackage{colortbl}
\usepackage{tabularx}
\definecolor{gcresultbg}{HTML}{E8F1F7}

\usepackage{microtype}
\AddToHook{env/abstract/begin}{\microtypesetup{activate=false}}
\AddToHook{env/abstract/end}{\par}
\AddToHook{env/abstract/after}{\microtypesetup{activate=true}}

\usepackage{multirow}

\DeclareMathOperator*{\argmax}{arg\,max}

\usepackage[pagebackref,breaklinks]{hyperref}
\hypersetup{colorlinks=true,linkcolor=black,citecolor=black,urlcolor=blue,
pdftitle={GeoCooker: Gain-Aware Recipe Search for Remote Sensing Vision Models},pdfauthor={Jin Bai, Bingxian Wu, Zhounan Yu, Huiyao Zhang, Yidan Zhang, Tang Liu, Maosong Sun, Zonghao Guo}}
\title{GeoCooker: Gain-Aware Recipe Search for Remote Sensing Vision Models}
\author{Jin Bai, Bingxian Wu, Zhounan Yu, Huiyao Zhang, Yidan Zhang, Tang Liu, Maosong Sun, Zonghao Guo}
\newenvironment{appinlinefigure}{%
  \par\smallskip\noindent\begin{minipage}{\columnwidth}\centering
}{\end{minipage}\par\smallskip}
\newcommand{\appwidepage}[1]{%
  \twocolumn[{\begin{minipage}{\textwidth}#1\end{minipage}\par\smallskip}]%
}
\definecolor{preprintabstract}{RGB}{235,242,248}
\definecolor{preprintheading}{RGB}{37,63,85}
\newcommand{\preprintauthor}[2]{\mbox{\textbf{#1}\textsuperscript{#2}}}

\begin{document}
\raggedbottom
\frenchspacing

\twocolumn[{%
{\centering\LARGE\bfseries
GeoCooker: Gain-Aware Recipe Search\\
for Remote Sensing Vision Models\par}
\vspace{1.25em}
{\centering\normalsize
\preprintauthor{Jin Bai}{1,*}\quad
\preprintauthor{Bingxian Wu}{1,3,*}\quad
\preprintauthor{Zhounan Yu}{1,3}\quad
\preprintauthor{Huiyao Zhang}{1}\par
\vspace{0.25em}
\preprintauthor{Yidan Zhang}{1}\quad
\preprintauthor{Tang Liu}{3}\quad
\preprintauthor{Maosong Sun}{2}\quad
\preprintauthor{Zonghao Guo}{2,\ensuremath{\dagger}}\par}
\vspace{0.8em}
{\centering\small
\textsuperscript{1}University of Chinese Academy of Sciences\par
\textsuperscript{2}Tsinghua University\par
\textsuperscript{3}State Key Laboratory of Resources and Environmental Information System,\par
Institute of Geographic Sciences and Natural Resources Research, CAS\par}
\vspace{0.45em}
{\centering\small
\href{mailto:baijin25@mails.ucas.ac.cn}{\nolinkurl{baijin25@mails.ucas.ac.cn}}\quad
\href{mailto:guozonghao96@outlook.com}{\nolinkurl{guozonghao96@outlook.com}}\par}
\vspace{1.1em}
\noindent\begingroup%
\setlength{\fboxsep}{10pt}%
\colorbox{preprintabstract}{%
\begin{minipage}{\dimexpr\textwidth-2\fboxsep\relax}
{\centering\bfseries\textcolor{preprintheading}{Abstract}\par}
\vspace{0.45em}
\noindent
Improving Earth observation (EO) vision models requires deciding which model changes to test under a limited training budget. Aggregate scores can obscure failures specific to object scale, orientation, or observation conditions.
We introduce \textbf{GeoCooker}, a framework for autonomous EO model development that searches over executable model recipes.
An LLM-based Researcher uses EO diagnostics and research knowledge to propose targeted changes and predict their effects. A Critic reviews each proposal, and an independent scoring step assigns initial exploration priorities.
Our gain-aware Monte Carlo tree search, \textbf{EO-UCT}, estimates branch values from model-quality gains measured through training and evaluation. It updates exploration priorities by comparing predicted effects with observed changes in EO diagnostics.
EO-UCT revisits earlier model states and retains the best model evaluated within budget.
GeoCooker improves average precision (AP$_{50:95}$) on HRSC2016 by 4.94 percentage points and mean AP (mAP$_{50:95}$) on DOTA-v2.0 by 3.76 percentage points.
On HRSC2016, GeoCooker uses 79\% fewer NPU-hours than Greedy LLM to reach the same development AP threshold.
GeoCooker also improves instance and semantic segmentation on iSAID-512.
\end{minipage}}%
\endgroup\par
\vspace{1em}
}]
\begingroup
\renewcommand{\thefootnote}{\fnsymbol{footnote}}
\footnotetext[1]{Equal contribution.}
\footnotetext[2]{Corresponding author.}
\endgroup

\section{Introduction}
\label{sec:intro}

Improving Earth observation (EO) vision models
requires more than achieving a higher evaluation
score; it requires deciding which model change
to test next. Aerial and satellite imagery exhibit
large variations in spatial resolution, object
scale, orientation, and scene density, creating
distinct performance bottlenecks across tasks and
observation conditions. A model may recognize small
objects but localize them imprecisely, or perform
well on elongated targets while missing others.
These failures call for different model changes,
from feature design and assignment to supervision
and data selection. As shown in
Fig.~\ref{fig:eoquest_motivation}(a),
human researchers draw on scientific knowledge
to design such changes, but each iteration
requires expert effort. Score-only automated
iteration (Fig.~\ref{fig:eoquest_motivation}(b))
can produce repeated edits without identifying
which EO bottleneck they target or systematically
revisiting alternative directions.
GeoCooker (Fig.~\ref{fig:eoquest_motivation}(c))
combines bottleneck diagnosis and research
knowledge to formulate testable recipes,
then uses tree search and experimental
feedback to guide subsequent research.

Autonomous research agents increasingly integrate hypothesis
generation, experimentation, and feedback-driven refinement.

\newpage
\noindent\begin{minipage}{\columnwidth}
    \captionsetup{hypcap=false}
    \centering
    \includegraphics[width=\linewidth]{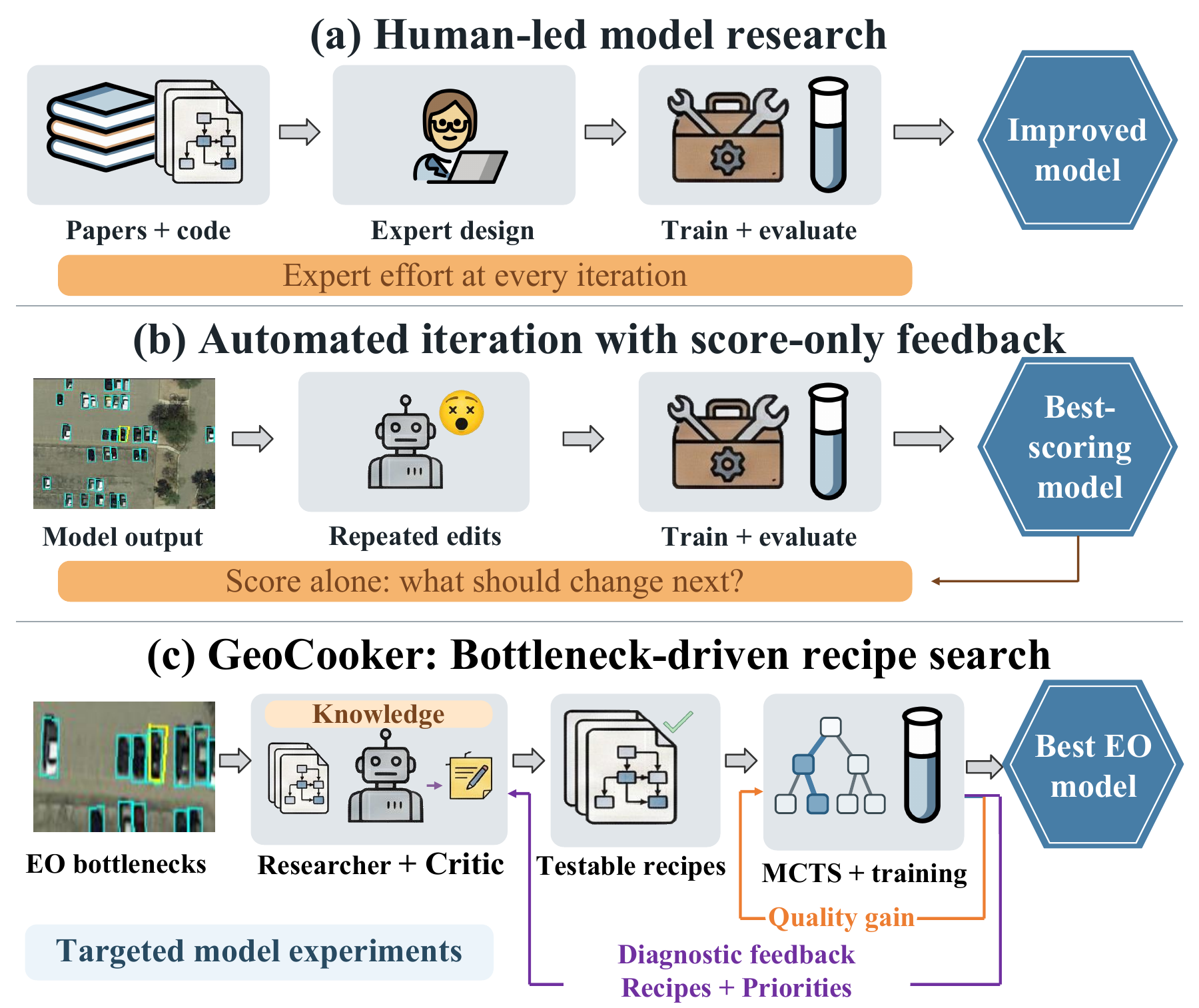}
    \captionof{figure}{\textbf{From model iteration to
    bottleneck-driven recipe search.}
    (a) Human-led research relies on expert design.
    (b) Score-only iteration measures model performance
    but offers limited guidance on what to change.
    (c) GeoCooker combines EO diagnosis and research
    knowledge to propose testable recipes, then uses
    model gains and diagnostic feedback to guide
    subsequent experiments.}

    \label{fig:eoquest_motivation}
\end{minipage}\par
\newpage

RingMoClaw~\cite{ringmoclaw}
combines specialized agents, critique, and accumulated experience for
remote sensing research. RSI4EO~\cite{rsi4eo} uses task harnesses and
verifiers to develop successive EO models, while MLEvolve~\cite{mlevolve}
explores structured search and experience reuse in algorithm discovery.
Building on these advances, we ask how EO bottlenecks and measured
experimental outcomes can determine which model change to test next.

Our key insight is that \emph{model-quality improvement and the
diagnostic response to a proposed change provide complementary evidence}.
A recipe may improve overall average precision (AP) while reducing
recall for its target object group; conversely, better localization
may not improve aggregate AP. Different mechanisms can also address
the same EO bottleneck. Each experiment therefore answers two questions:
\emph{How much did the model improve?} and
\emph{How did the measured diagnostics compare with the recipe's
predicted effects?} We introduce \textbf{GeoCooker}, a gain-aware
framework that uses this complementary experimental
evidence to search over executable EO model recipes.

We define
a \emph{model recipe} as an executable change
to a parent model program, paired with explicit
predictions about its expected effects.
Recipes modify model components, supervision,
assignment, or data use to address observed
EO bottlenecks. The Researcher analyzes EO diagnostics and draws
on paper methods and reference code to formulate
candidate recipes. A Critic reviews
their rationale, predicted responses, and
implementation feasibility before execution.
This process connects domain-specific failures
with concrete, testable model modifications.

\begin{figure*}[t]
    \centering
    \includegraphics[width=\textwidth]{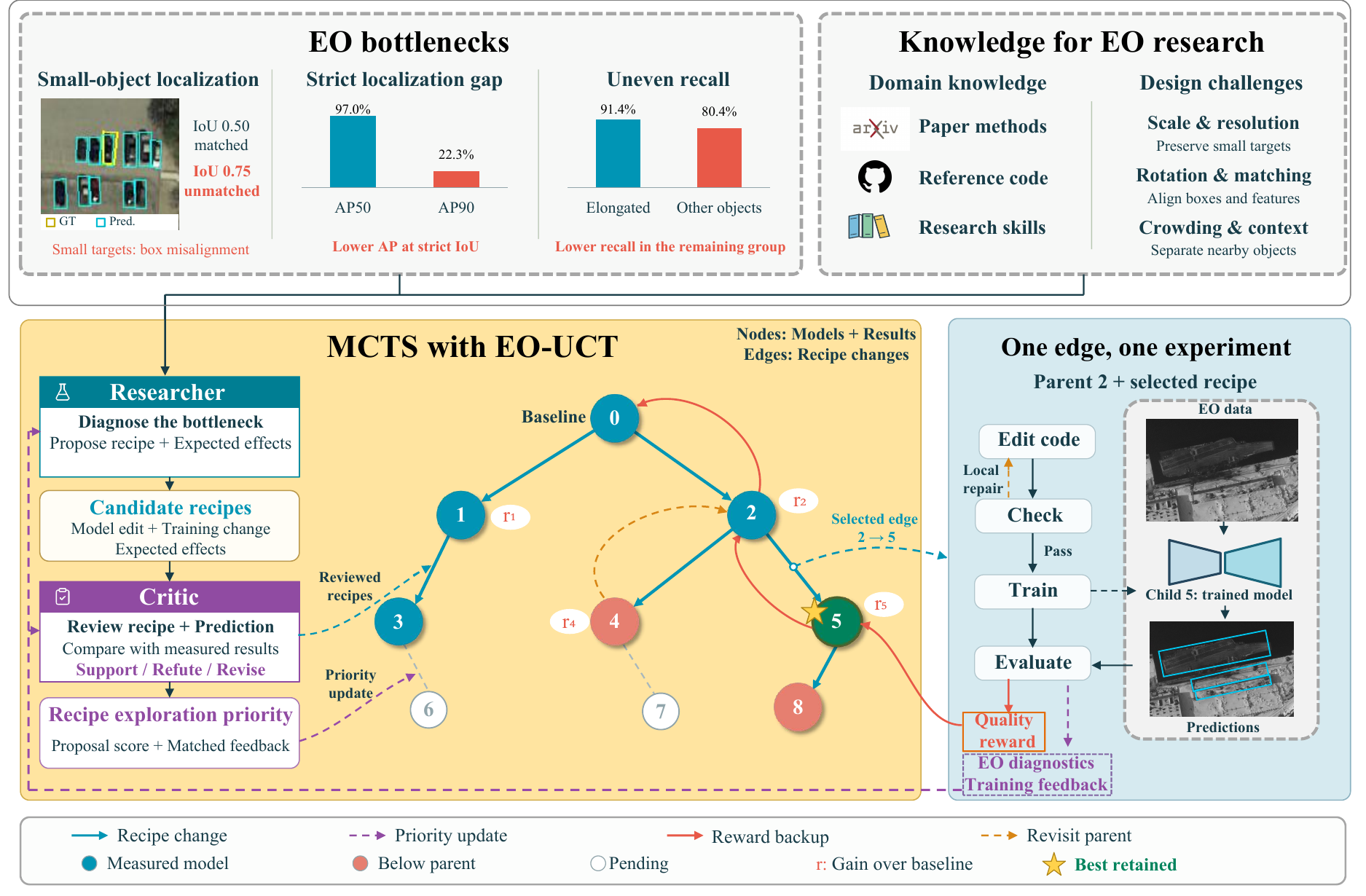}
    \caption{\textbf{Overview of GeoCooker.}
    EO diagnostics and research knowledge guide recipe generation and review.
    Nodes represent model-program states; edges represent executable changes.
    Selected recipes are implemented, trained, and evaluated. Measured gains
    update branch values, while prediction-matched diagnostic feedback
    adjusts exploration priorities for related recipes. The tree is schematic.}

    \label{fig:eoquest_framework}
\end{figure*}

To guide this process, we develop \textbf{EO-UCT},
a gain-aware Monte Carlo tree search (MCTS)
method (Fig.~\ref{fig:eoquest_framework}).
The search tree represents model-program states
as nodes and executable recipe changes as edges.
An agent-guided proposal prior captures initial
research preferences informed by EO diagnostics
and model-design knowledge, while real training
and evaluation provide quality gains to estimate
branch values. Prediction-matched diagnostic
feedback further refines exploration priorities.
EO-UCT combines these priors with empirical
branch values and visit statistics to explore
competing recipes, revisit earlier model states,
and retain the best evaluated model within
a bounded research budget.

We conduct our main evaluation on oriented object
detection using HRSC2016 (HRSC) and DOTA-v2.0.
On HRSC, GeoCooker improves AP$_{50:95}$
from 69.94\% to 74.88\%, a gain of
4.94 percentage points.
On DOTA-v2.0, it improves
mean AP (mAP$_{50:95}$) from 38.98\% to 42.74\%,
achieving a gain of 3.76 percentage points.
The discovered recipes address distinct bottlenecks
in geometric localization and category exposure.
An extension to instance and semantic segmentation
on iSAID-512 applies the same research process
to mask prediction and pixel-level supervision.

Our main contributions are summarized as follows:
\begin{itemize}

    \item \textbf{Bottleneck-guided recipe generation.}
    We formulate EO model research as a search over
    testable recipes, combining task-specific
    diagnostics and research knowledge to propose
    executable model changes with predicted effects.

    \item \textbf{Gain-aware EO-UCT recipe search.}
    We combine empirical branch values from
    measured model-quality gains with exploration
    priors updated by prediction-matched EO
    feedback to guide experiment selection.

    \item \textbf{Autonomous EO model discovery.}
    We demonstrate that GeoCooker autonomously
    discovers and evaluates bottleneck-specific
    model recipes, achieving improvements across
    oriented object detection, instance segmentation,
    and semantic segmentation.
\end{itemize}

\section{Related work}
\label{sec:related_work}

\paragraph{EO model design and error diagnosis.}
Earth observation (EO) models must account for variations in
resolution, object scale, orientation, and observation conditions.
Scale-MAE~\cite{scalemae} incorporates spatial scale into representation
learning, while SatMAE~\cite{satmae} exploits temporal and multispectral
information. GEO-Bench~\cite{geobench} supports evaluation across EO tasks.
For oriented detection, S$^2$A-Net~\cite{s2anet} aligns features with rotated
objects, and ReDet~\cite{redet} learns rotation-equivariant representations.
Complementary detection mechanisms include multiscale features in
feature pyramid networks (FPN)~\cite{app_lin2017fpn}, adaptive training
sample selection in ATSS~\cite{app_zhang2020atss}, and classification--localization
alignment in TOOD~\cite{app_feng2021tood}.
TIDE~\cite{tide} diagnoses localization failures, missed objects, and other
errors hidden by aggregate metrics.
GeoCooker connects these diagnostics with model-design knowledge to
form executable recipes with predicted effects.

\paragraph{Autonomous model research.}
Autonomous research agents increasingly
integrate model design, code modification,
experiment execution, and feedback.
AIDE~\cite{aide} explores code solutions
through tree-based drafting, debugging,
and improvement.
The AI Scientist-v2~\cite{ai_scientist_v2}
uses agentic tree search to organize
hypothesis generation and experimentation.
In remote sensing, RingMoClaw~\cite{ringmoclaw}
combines specialized research agents,
independent critique, and accumulated
experience to guide model improvement.
RSI4EO~\cite{rsi4eo} formulates EO tasks
through harnesses and verifiers, enabling
agents to build and improve successive
model generations.
GeoCooker focuses on the connection between
an observed EO bottleneck, an executable change,
and its predicted response. It pairs recipe
formation with experiment selection, using
measured outcomes to evaluate both the model
and the expectation that motivated its change.

\paragraph{Tree search for model research.}
Monte Carlo tree search provides a framework
for exploring alternative decisions using
measured outcomes.
Upper confidence bounds applied to trees
(UCT)~\cite{kocsis2006} balances empirical
value and exploration, while prior-guided
MCTS, as used in AlphaZero~\cite{silver2018},
incorporates action preferences into selection.
I-MCTS~\cite{imcts} combines introspective
search with estimated and measured values.
ML-Master~\cite{mlmaster} integrates exploration
and reasoning through selective experience
reuse, while MLEvolve~\cite{mlevolve}
extends tree search with information sharing
across research branches.
For remote sensing visual grounding,
GeoViS~\cite{geovis} searches image regions
using geospatial rewards. EO-UCT instead
searches executable model changes whose
outcomes require training and evaluation.
Measured quality gains update branch values;
feedback matched to recorded mechanisms and
predicted effects updates exploration priorities.

\section{Method}
\label{sec:method}

GeoCooker formulates autonomous EO model
development as gain-aware recipe search.
As shown in Fig.~\ref{fig:eoquest_framework},
a Researcher draws on EO diagnostics and
research knowledge to propose testable model
changes, while a Critic reviews their
predicted effects. EO-UCT organizes these
recipes into a search tree and uses real
experiments to guide model discovery.

\subsection{Research objective and recipe search tree}
\label{sec:research_tree}

We study autonomous model improvement for an
EO task $\tau$ with training data, a development
set, and an evaluation protocol.
Starting from a baseline model $s_0$,
GeoCooker selects model recipes under a
research budget $B=(K_{\max},\mathbf C_{\max})$.
Here $K_{\max}$ limits the number of committed recipe
experiments, and $\mathbf C_{\max}$ bounds available resources.
We denote the $i$-th commitment by $K_i$ and use the same label
for its measured model when evaluation completes.
These indices indicate research order rather than tree depth
or MCTS visit counts.
For a research policy $\pi$, let
$\mathcal V_\pi(B)$ denote the models evaluated
within this budget.
Our goal is to maximize the quality of the
best model discovered:
\begin{equation}
\max_{\pi}\;
\mathbb E\!\left[
\max_{s\in\{s_0\}\cup\mathcal V_\pi(B)}
q_\tau(s)
\right].
\label{eq:research_objective}
\end{equation}
Here $q_\tau(s)$ measures development-set task quality
in fraction units; we write $q(s)$ for a fixed task.
Our main detection study uses box AP$_{50:95}$.
The segmentation extension uses mask AP$_{50:95}$
or mean intersection over union (mIoU), each with its own
baseline and search tree.

We represent model development as a
\emph{recipe search tree} $\mathcal T$.
Each measured node
$s=(p_s,\boldsymbol{\theta}_s,\mathbf m_s,\mathbf e_s)$
stores a model program $p_s$, trained
parameters $\boldsymbol{\theta}_s$, evaluation metrics
$\mathbf m_s$, and EO diagnostics $\mathbf e_s$.
An edge $(s,a)$ represents a recipe $a$
that modifies its parent program.
Executing the recipe produces a new model,
which becomes a measured node after training
and evaluation.
Children inherit program changes along their
parent paths and train from the task's common
pretrained initialization. Each successfully executed recipe
is trained and evaluated under the same task protocol.

The tree preserves alternative paths of
model improvement.
Different recipes can be explored from
the same parent, and a lower-scoring model
may lead to a stronger descendant.
GeoCooker uses these paths to revisit earlier
model states and explore competing research directions.

The recipe search space grows as research proceeds.
At each expanded model state, the Researcher combines
EO bottlenecks and research knowledge to propose candidate
changes, and the Critic reviews their feasibility.
EO-UCT selects among untested recipes and evaluated
branches with unexplored descendants.

\subsection{Bottleneck-driven recipe generation}
\label{sec:scientific_interventions}

EO diagnostics identify concrete targets
for model improvement.
For detection, differences in AP across
intersection-over-union (IoU) thresholds reveal localization gaps,
while object-group recall exposes
weaknesses related to scale and geometry.
Training feedback further reveals
the model's optimization behavior.
For example, a large gap between
AP$_{50}$ and AP$_{90}$ suggests that
objects are detected but not precisely
localized.
On HRSC, we also examine recall for
elongated objects and their complement
to identify group-specific bottlenecks.

The Researcher combines structured EO measurements
with textual method cards and tool-accessed source
code to propose model changes. Research instructions guide evidence inspection
and competing hypotheses (Appendix~\ref{sec:s_prompts}).
We define a \emph{model recipe} as
$a=(\Delta_a,\mathbf d_a,\sigma_a)$,
where $\Delta_a$ specifies an executable
program change, $\mathbf d_a$ describes
the expected directions of metric changes,
and $\sigma_a$ identifies the affected
computational mechanism.
The recorded mechanism signature describes the
changed computation, affected branches, and
preserved dependencies; it identifies which
experimental records can contribute feedback.
Each recipe links its proposed change
to the observed bottleneck, supporting
knowledge, and expected experimental
response.

Recipes can modify feature representations,
prediction heads, supervision, assignment,
or data use.
Related changes may form one recipe when
they test a common hypothesis, while
competing explanations motivate separate
candidates.
The Critic reviews each recipe's mechanism,
predictions, and implementation feasibility.
Reviewed predictions and mechanism signatures
are fixed before execution to guide result
interpretation and updates to related recipes.

For example, an HRSC matching recipe targets strict localization
by extending polygon-overlap assignment from the one-to-many
to the one-to-one detection branch, with higher AP$_{90}$ as its
predicted effect. It links the bottleneck to a concrete computation
and measurable outcome.

New measurements return to the Researcher
for subsequent recipe generation and
provide EO-UCT with feedback for exploring
related model changes.

\subsection{EO-UCT: gain-aware recipe search}
\label{sec:eo_uct}

EO-UCT adapts prior-guided tree search~\cite{kocsis2006,silver2018}
to executable model recipes. Quality gains measured through training
and evaluation determine branch values. An agent-guided prior expresses
initial research preferences, while diagnostic feedback matched to
recorded predictions updates exploration priorities.

\paragraph{Model-quality reward.}
Each evaluated model receives a reward
equal to its quality gain over the baseline.
For an edge $(s,a)$, we average the rewards
of distinct measured nodes reached
through that edge:
\begin{equation}
\begin{aligned}
r(s') &= q(s')-q(s_0),\\
Q_t(s,a) &=
\frac{1}{n_t(s,a)}
\sum_{s'\in\mathcal L_t(s,a)}
r(s').
\end{aligned}
\label{eq:quality_reward}
\end{equation}
Here $\mathcal L_t(s,a)$ contains the
measured nodes reached through the edge
by decision $t$, and
$n_t(s,a)=|\mathcal L_t(s,a)|$. For unvisited edges, $n_t(s,a)=0$;
the empirical mean is defined when $n_t(s,a)>0$.
Each experiment contributes its reward
once along its ancestor path.
The parent visit count is
$N_t(s)=\sum_b n_t(s,b)$, summed over
all child edges, including branches
closed to further exploration.
While our objective is to discover the
best individual model, the empirical mean $Q_t$
estimates branch value for future recipe selection.

\paragraph{Diagnostic feedback.}
Branch values measure baseline-relative model gains; diagnostic feedback
compares parent-relative responses with recorded recipe predictions.
The two signals guide branch valuation and exploration, respectively.

For an experiment $o$ with parent $s_o$
and measured child $s'_o$, let
$\Delta q_o=q(s'_o)-q(s_o)$ denote its
parent-relative quality change, and let
$\Delta m_{o,j}$ denote the corresponding
change in diagnostic metric $j$.
To guide a candidate recipe $a$, EO-UCT
uses earlier experiments whose recorded signature
exactly matches $\sigma_a$ as a string.
The set $\mathcal J_{o,a}$ contains
diagnostics with available measurements
and matching predicted directions in both
the earlier experiment and candidate $a$.
We denote the expected direction by
$d_{a,j}\in\{-1,+1\}$.

The diagnostic feedback is
\begin{equation}
v_o^{\mathrm{EO}}(a)=
\begin{cases}
-1, &
\exists j\in\mathcal J_{o,a}:
d_{a,j}\Delta m_{o,j}<0,\\
\operatorname{sgn}(\Delta q_o), &
\text{otherwise}
\end{cases}.
\label{eq:hypothesis_response}
\end{equation}
In our detection setting, the diagnostic
axes include AP$_{90}$, target-group
recall, and complement-group recall.

A response opposite to a predicted direction produces negative EO
feedback even when overall AP improves. Otherwise, feedback follows
the parent-relative quality change, with $\operatorname{sgn}(0)=0$.
Thus, an improved model can be retained while its diagnostic record
contributes negative feedback to eligible related recipes.
Diagnostic improvement alone does not turn an overall quality decrease
into positive feedback.

\paragraph{Recipe selection.}
The Critic determines which recipes enter a parent's
candidate menu. A separate scoring call evaluates
accepted recipes against the parent measurements
and reviewed rationale, producing research-potential
scores $u(s,a)$. Their softmax defines
$P_0(a\mid s)\propto\exp(u(s,a))$ within the menu.
The menu and initial scores are fixed at expansion;
subsequent measurements update exploration priorities.
Appendices~\ref{sec:s_feedback_config}--\ref{sec:s_eo_diagnostics} detail candidate scoring, search parameters,
and diagnostic matching.

At the HRSC root, three reviewed recipes target
angle supervision, polygon matching, and
training-sample exposure. An independent scoring
call assigns research-potential scores of
5, 4, and 3, yielding initial priors of
0.665, 0.245, and 0.090, respectively.
EO-UCT first selects angle supervision for
training and evaluation. The measured quality
gain updates its branch value, while the
diagnostic response is checked against the
recipe's predicted effects to inform
subsequent exploration.

Let $\mathcal O_t(s,a)$ contain distinct
earlier experiments available before
decision $t$ whose reviewed computational
signature matches $\sigma_a$ and whose
parent-relative quality change can be measured.
Diagnostic comparisons use only the
available axes in $\mathcal J_{o,a}$.
We aggregate their responses and update
the exploration prior as
\begin{align}
E_t(s,a)&=
\frac{
\sum_{o\in\mathcal O_t(s,a)}
v_o^{\mathrm{EO}}(a)}
{1+|\mathcal O_t(s,a)|},
\label{eq:eo_evidence}\\
P_t(a\mid s)&=
\frac{
P_0(a\mid s)\exp(E_t(s,a))}
{\sum_{b\in\mathcal A_t(s)}
P_0(b\mid s)\exp(E_t(s,b))}.
\label{eq:eo_prior}
\end{align}
Here $\mathcal A_t(s)$ contains
unmeasured recipes and measured branches
with available descendants. Closed or exhausted
branches are excluded from this normalization.
The feedback term $E_t$ summarizes
the responses of related experiments,
while its denominator moderates updates
from limited observations.
When no matching experiment is available,
$E_t(s,a)=0$, and the recipe retains its
initial preference before normalization
over available actions.

The two terms play complementary roles: $Q_t$ estimates branch value
from measured gains, while $P_t$ combines initial research preferences
with feedback from earlier experiments.

EO-UCT selects the next action by combining
empirical branch values, updated priors,
and visit counts:
\begin{equation}
a_t^*=
\argmax_{a\in\mathcal A_t(s)}
\left[
\widehat Q_t(s,a)+
cP_t(a\mid s)
\frac{\sqrt{N_t(s)}}{1+n_t(s,a)}
\right].
\label{eq:eo_selection}
\end{equation}
For a visited edge,
$\widehat Q_t(s,a)=Q_t(s,a)$.
An unvisited edge uses its parent's
measured gain $q(s)-q(s_0)$ as its initial
value, treating the parent as the
starting estimate until the recipe
is evaluated.
When a parent has no visits, selection
follows the highest updated prior.
The coefficient $c$ controls exploration
relative to measured model gains.

Algorithm~\ref{alg:eoquest} summarizes the search.
Selection follows a path $\mathcal P$ from the baseline
to an unmeasured recipe. The record set $\mathcal O$ stores
completed experiments, and $z$ denotes an execution outcome.
This allows GeoCooker to continue promising research
branches, revisit model states, and explore
alternative changes under a bounded research budget.

\begin{algorithm}[t]
\caption{GeoCooker: Gain-Aware Recipe Search}
\label{alg:eoquest}
\begin{algorithmic}[1]
\Require EO task $\tau$, baseline $s_0$, budget $B$
\Ensure Best evaluated model $s^\star$
\State $\mathcal T\gets\{s_0\}$,
       $\mathcal O\gets\emptyset$, $s^\star\gets s_0$
\While{budget permits another recipe}
    \State Expand nodes; freeze recipes, predictions,
           signatures, and initial priors
    \If{no available recipe remains}
        \State \textbf{break}
    \EndIf
    \State Update $P_t$ from $\mathcal O$ using
           Eqs.~\eqref{eq:hypothesis_response}--\eqref{eq:eo_prior}
    \State $(\mathcal P,s,a)\gets
           \Call{Select}{\mathcal T,P_t}$
           \Comment{Eq.~\eqref{eq:eo_selection}}
    \State Commit $(s,a)$
    \State $z\gets\Call{Execute}{s,a}$;
           account for its cost
    \If{$z$ yields a measured model $s'$}
        \State Add $s'$ to $\mathcal T$;
              log eligible records in $\mathcal O$
        \State Back up $r(s')$ once along $\mathcal P$
        \State $s^\star\gets
               \argmax_{v\in\{s^\star,s'\}}q(v)$
    \EndIf
\EndWhile
\State \Return $s^\star$
\end{algorithmic}
\end{algorithm}

\begin{table*}[t]
\centering
\caption{\textbf{Model quality on HRSC2016 and DOTA-v2.0.}
HRSC reports on 453 images; DOTA on 593 validation images after merging
tiled predictions. AP$_{50:95}$ averages IoU thresholds from 0.50 to 0.95
in 0.05 steps; DOTA mAP averages 18 classes. Nine category AP$_{50}$
scores are shown. Values are percentages. B0 and GeoCooker are the
starting and returned models.}

\label{tab:gc_model_quality}
\fontsize{8}{9.5}\selectfont
\setlength{\tabcolsep}{3.0pt}
\renewcommand{\arraystretch}{1.15}
\begin{tabularx}{\textwidth}{lrrrr*{9}{>{\raggedleft\arraybackslash}X}}
\toprule
 & \multicolumn{2}{c}{HRSC2016} & \multicolumn{11}{c}{DOTA-v2.0} \\
\cmidrule(lr){2-3}\cmidrule(lr){4-14}
 & \multicolumn{2}{c}{Overall} & \multicolumn{2}{c}{Overall} & \multicolumn{9}{c}{Category AP$_{50}$} \\
\cmidrule(lr){2-3}\cmidrule(lr){4-5}\cmidrule(lr){6-14}
Method & AP$_{50:95}$ & AP$_{50}$ & mAP$_{50:95}$ & mAP$_{50}$ & SV & LV & SH & BR & GTF & HA & CC & AIR & HP \\
\midrule
Oriented R-CNN~\cite{xie2021oriented} & 47.87 & 83.74 & 20.42 & 39.63 & 61.95 & 34.49 & 78.27 & 26.41 & 52.64 & 45.99 & 0.01 & 37.06 & 0.00 \\
S$^2$A-Net~\cite{s2anet} & 24.92 & 67.74 & 19.73 & 40.32 & 61.64 & 39.97 & 80.47 & 27.68 & 59.39 & 46.24 & 0.00 & 33.98 & 0.00 \\
Rotated RetinaNet~\cite{lin2017retinanet,zhou2022mmrotate} & 3.42 & 16.42 & 16.98 & 34.16 & 38.10 & 24.00 & 67.31 & 17.38 & 48.64 & 34.43 & 0.00 & 36.51 & 0.00 \\
FCOS-PSC~\cite{yu2023psc} & 22.40 & 63.93 & 13.26 & 28.25 & 44.49 & 23.29 & 52.91 & 21.11 & 33.44 & 24.05 & 0.00 & 9.03 & 0.00 \\
RTMDet-tiny~\cite{lyu2022rtmdet} & 4.69 & 20.23 & 9.17 & 20.42 & 36.32 & 20.72 & 50.90 & 0.00 & 1.10 & 5.48 & 0.00 & 0.00 & 0.00 \\
\midrule
YOLO26n-OBB (B0) & 69.94 & 95.64 & 38.98 & 64.38 & 79.09 & 73.14 & 92.23 & 44.44 & \textbf{71.62} & 68.28 & \textbf{3.75} & 57.67 & 0.00 \\
\rowcolor{gcresultbg}
\textbf{GeoCooker (Ours)} & \textbf{74.88} & \textbf{97.90} & \textbf{42.74} & \textbf{68.68} & \textbf{82.24} & \textbf{82.92} & \textbf{92.90} & \textbf{52.51} & 71.09 & \textbf{75.76} & 0.12 & \textbf{69.60} & \textbf{50.00} \\
\bottomrule
\end{tabularx}
\par\vspace{2pt}
\begin{minipage}{\textwidth}\fontsize{8}{9.5}\selectfont
SV: small vehicle; LV: large vehicle; SH: ship; BR: bridge; GTF: ground track field; HA: harbor; CC: container crane; AIR: airport; HP: helipad.
\end{minipage}
\end{table*}

\subsection{Recipe execution and model return}
\label{sec:experiment_feedback}

The Researcher implements each selected
recipe through program changes and
executable checks.
Local repairs preserve its intended
mechanism, and successful implementations
proceed to training and evaluation.
The resulting model and diagnostic
measurements return to the search tree,
informing subsequent recipe generation
and selection.

Each committed recipe incurs its actual
implementation, repair, training, and
evaluation costs.
Every completed evaluation contributes its measured
reward; execution failures consume the recipe
commitment without producing a model-quality reward.
GeoCooker stops when its budget is reached
or no available recipe remains, returning
the highest-quality evaluated model
$s^\star$.
The selected model is then evaluated
under the final evaluation protocol.

\section{Experiments}
\label{sec:geocooker_experiments}

\begin{figure}[t]
\centering
\includegraphics[width=0.9\columnwidth]{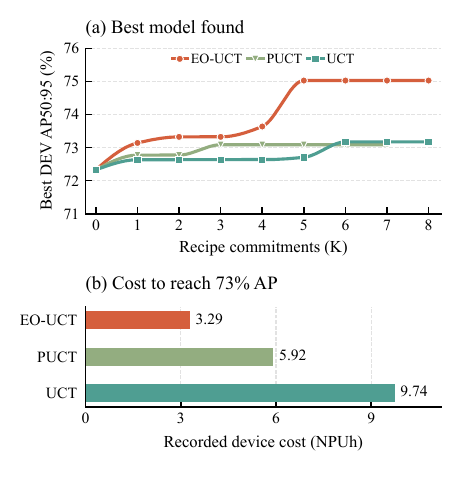}
\caption{\textbf{Model discovery over experiments and device cost.}
(a) Best-so-far HRSC development AP$_{50:95}$ by
recipe commitment. Markers show measurements.
(b) Recorded NPU-hours to first exceed 73\% development AP.
EO-UCT denotes GeoCooker (Full).}
\label{fig:gc_search}
\end{figure}

\begin{figure*}[t]
\centering
\includegraphics[width=\textwidth]{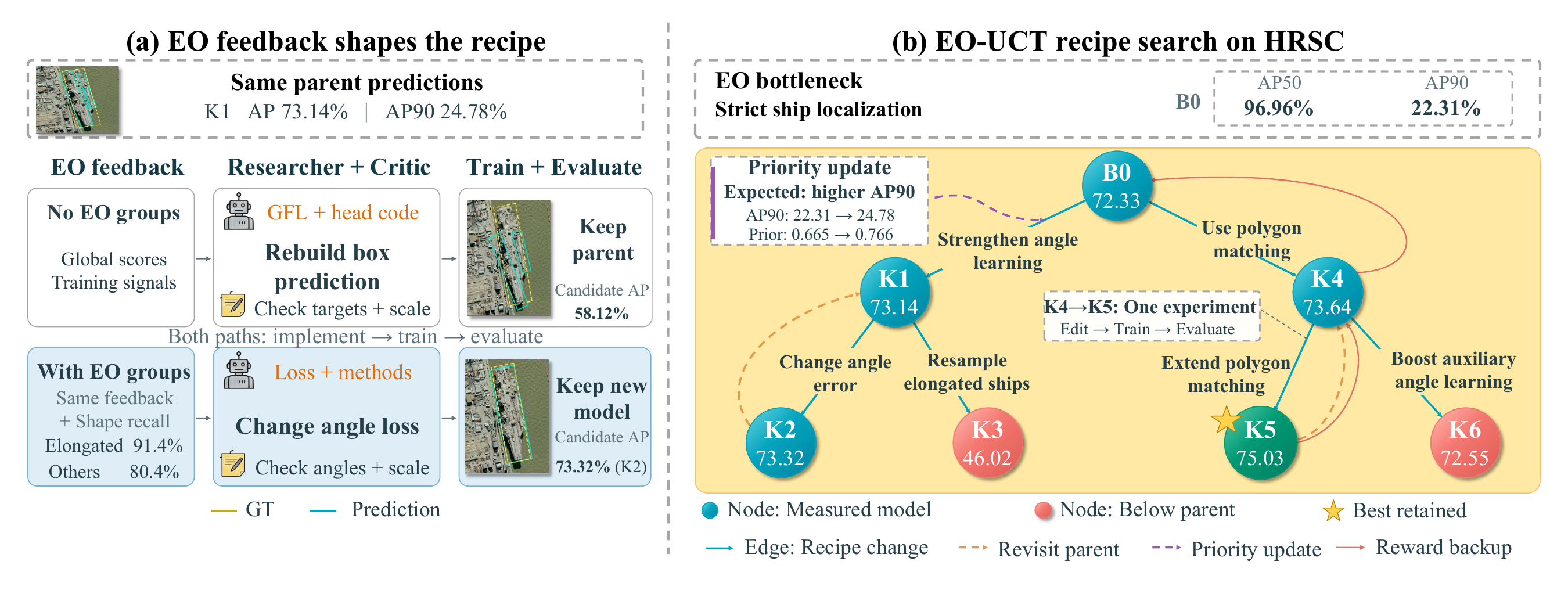}
\caption{\textbf{From EO feedback to recipe search.}
(a) Two recorded continuations of equivalent parent predictions show how
diagnostics and knowledge shape model changes. Evaluation determines
which models are retained. (b) The first six HRSC commitments show
competing modifications, parent revisits, and retention of K5. The inset
shows K1's predicted response, measured AP$_{90}$, and prior update.
Node scores are development AP$_{50:95}$ (\%); crops use confidence
$\geq0.25$.}

\label{fig:gc_case}
\end{figure*}

We examine how EO diagnostics guide recipe formation, how search
allocates experiments, and how measured outcomes inform model retention
and subsequent research. HRSC and DOTA-v2.0 test geometric localization
and category exposure, with component studies and recorded trajectories
(Figs.~\ref{fig:gc_search} and \ref{fig:gc_case}). Instance and semantic
segmentation on iSAID-512 extend the study to mask and pixel supervision.

\subsection{Experimental Setup}
\label{sec:gc_setup}

\paragraph{Datasets and evaluation.}
HRSC2016~\cite{liu2017hrsc} uses 436 training images,
181 development images for recipe selection, and 453 images for
reporting selected models. DOTA-v2.0~\cite{ding2022dota} contains
18 object categories. Its 1,830 original training images are split
into 1,464 search-training and 366 search-development images before
tiling. Final predictions are merged in source-image coordinates
and evaluated on all 593 original validation images.
We report polygon-IoU AP$_{50:95}$ (AP), AP$_{50}$, and diagnostic
AP$_{90}$; DOTA mAP averages all 18 classes. Values are percentages
and gains are percentage points (pp).

\paragraph{Research protocol.}
Both detection settings start from YOLO26n-OBB~\cite{jocher2026yolo26} (B0).
Candidates and B0 share task-specific pretrained initialization
and training protocols: 40 epochs, with 280 optimizer updates
on HRSC and 8,600 on DOTA. Researcher and Critic use
GLM-5.3-Flash in separate sessions with structured diagnostics,
textual method cards, and source-reading tools.
HRSC supports component analysis; DOTA tests data-recipe
discovery. We compare UCT, prior-guided tree search (PUCT),
and GeoCooker (Full), which uses EO-UCT.
HRSC allows up to eight committed recipes; component variants
share a budget cap of six recipe commitments.
Each commitment covers one recipe, including implementation failure
and local repair.

\subsection{Bottleneck-Driven Recipe Discovery}
\label{sec:gc_models}

\paragraph{Localization-driven discovery on HRSC.}
The gap between AP$_{50}$ and AP$_{90}$ motivates recipes for strict
ship localization. GeoCooker revisits B0 to test exact polygon-overlap
matching in the one-to-many branch (K4). The one-to-one branch still uses
the original overlap approximation, motivating K5 to extend the change
to that branch with higher AP$_{90}$ as its predicted response
(Fig.~\ref{fig:gc_case}(b)). Both assignment branches use polygon geometry,
while the parent regression loss is preserved (Appendix~\ref{sec:s_polygon}).
The returned model improves reporting AP from 69.94 to \textbf{74.88}
(\textbf{+4.94 pp}) and AP$_{50}$ from 95.64 to 97.90
(Table~\ref{tab:gc_model_quality}).

\paragraph{Exposure-driven discovery on DOTA-v2.0.}
DOTA presents uneven exposure to rare categories. Early diagnostics
found almost no valid predictions for container cranes and helipads,
whose training exposure involved only 11 and 4 original images.
GeoCooker reallocates sampling toward patches containing these categories
while preserving epoch length and optimizer updates (Appendix~\ref{sec:s_resampling}). After repairing data alignment, it trains and evaluates the
recipe before model selection.
The returned model reaches \textbf{42.74 mAP$_{50:95}$}
(\textbf{+3.76 pp}) and 68.68 mAP$_{50}$ (+4.30 pp).
Category AP$_{50}$ gains include 9.78 pp for large vehicles,
8.07 for bridges, and 11.93 for airports; helipads rise from 0 to 50.00.
Container cranes decrease from 3.75 to 0.12. These contrasting responses
separate the overall gain used for model retention from the category
diagnostics that identify remaining research targets.

\subsection{Ablation Study of GeoCooker}
\label{sec:gc_ablation}

Autonomous model research must identify a useful problem,
formulate a change, and allocate experiments among alternatives.
Table~\ref{tab:gc_ablation} compares these decisions under a
six-commitment cap. Full returns \textbf{75.03 development AP}.

\begin{table}[!htbp]
\centering
\caption{\textbf{End-to-end component analysis on HRSC.}
Best development AP$_{50:95}$ within six recipe commitments.
Each variant changes one component and independently generates recipes
from common B0 (72.33). $\Delta$ is relative to GeoCooker (Full), in pp.
Appendix~\ref{sec:s_discovery} gives execution details.}
\label{tab:gc_ablation}
\small
\setlength{\tabcolsep}{4pt}
\begin{tabular}{lrr}
\toprule
Variant & DEV AP & $\Delta$ (pp) \\
\midrule
\rowcolor{gcresultbg}
\textbf{GeoCooker (Full)} & \textbf{75.03} & --- \\
w/o EO group diagnostics & 73.14 & $-1.89$ \\
w/o external knowledge & 73.14 & $-1.89$ \\
AP-only prior & 73.22 & $-1.81$ \\
w/o feedback prior updates & 72.87 & $-2.16$ \\
Sequential search & 73.12 & $-1.91$ \\
w/o independent Critic & 73.09 & $-1.94$ \\
\bottomrule
\end{tabular}
\end{table}

\paragraph{Forming targeted recipes.}
Removing geometry-group diagnostics returns 73.14 AP
(1.89 pp below Full), with overall AP, AP$_{90}$, and training
feedback still available. Removing the designated external
knowledge resources also returns 73.14 AP; parent code and
measurement tools remain available.
EO diagnostics and external knowledge each improve the
quality of the returned model.

\paragraph{Allocating experiments.}
Removing feedback-based prior updates returns 72.87 AP
(2.16 pp below Full), and replacing tree search with sequential
research returns 73.12 AP (1.91 pp below).
Removing independent Critic review returns 73.09 AP
(1.94 pp below).

\paragraph{What does the feedback measure?}
The AP-only variant uses the sign of the change in development AP
from the parent to update exploration priors. Full and AP-only both use EO
diagnostics to propose recipes and measured gains to value branches.
Both reach 73.14 AP with the same change to angle
supervision. Their searches then diverge. AP-only reaches 73.22 AP
by changing the box-regression loss. Full revisits B0 and changes
how training examples are matched to targets, reaching 75.03 AP
within the same six commitments.

\subsection{Search Efficiency under a Research Budget}
\label{sec:gc_search}

Figure~\ref{fig:gc_search} compares EO-UCT, PUCT, and UCT research
trajectories with independently generated recipes from common B0.
It reports best-so-far development AP and the cost of exceeding
73\% AP. GeoCooker reaches this
threshold after one recipe at \textbf{3.29} neural processing unit hours
(NPUh), compared with three recipes and 5.92 NPUh for PUCT, and six
recipes and 9.74 NPUh for UCT. At six commitments, best-so-far AP is
75.03, 73.09, and 73.17, respectively. GeoCooker finds an early improvement at K1, then revisits B0
and extends the polygon-matching branch to discover K5, its best model,
while retaining the strongest evaluated model throughout exploration.

\begin{figure}[!htb]
\centering
\includegraphics[width=\columnwidth]{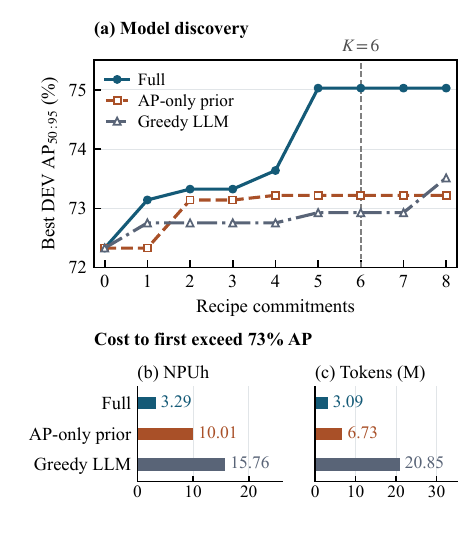}
\caption{\textbf{Model discovery and cost on HRSC.}
(a) Best development AP$_{50:95}$ over eight commitments from B0.
The dashed line marks the six-commitment budget in
Table~\ref{tab:gc_ablation}. (b, c) Recorded NPUh and tokens
through the first result above 73\% development AP, at the first, second, and eighth commitments for Full, AP-only prior,
and Greedy LLM, respectively.}
\label{fig:s_feedback_discovery}
\end{figure}

\paragraph{Direct iteration and search cost.}
A greedy LLM proposes one change at a time from the best model's
code and development AP. It uses the same GLM-5.3-Flash model and
HRSC training protocol as GeoCooker.
Figure~\ref{fig:s_feedback_discovery} follows both searches and the
AP-only variant for eight commitments. Greedy LLM first exceeds
73\% AP on its eighth attempt, when it reduces the cap on positives
per target from three to two. Its 73.51 AP surpasses the AP-only
variant (73.22) but remains below GeoCooker (75.03).
The cost of first crossing 73\% AP also differs. GeoCooker uses
3.29 NPUh and 3.09 million recorded tokens, AP-only uses 10.01 NPUh
and 6.73 million tokens, and Greedy LLM uses 15.76 NPUh and 20.85
million tokens. Appendix~\ref{sec:s_cost} defines both cost measures.

\begin{table}[!ht]
\centering
\caption{\textbf{HRSC discovery with adapted workflows.}
Each workflow starts from B0 (72.33 development AP$_{50:95}$) with a
cap of five commitments. Returned AP is development AP$_{50:95}$ (\%).
Full evaluations include 40 epochs of training and development evaluation.}
\label{tab:s_external}
\small
\setlength{\tabcolsep}{3pt}
\begin{tabularx}{\columnwidth}{@{}Xccr@{}}
\toprule
Workflow & Commits & \shortstack{Full\\evals} & \shortstack[r]{Returned\\DEV AP} \\
\midrule
\rowcolor{gcresultbg}GeoCooker Full & 5 & 5 & \textbf{75.03 (K5)} \\
AIDE & 5 & 5 & 73.26 (K4) \\
RingMoClaw & 3 & 0 & 72.33 (B0) \\
\bottomrule
\end{tabularx}
\end{table}

\paragraph{Adapted research workflows.}
We also compare GeoCooker with adaptations of AIDE~\cite{aide}
and RingMoClaw~\cite{ringmoclaw} under a five-commitment cap
(Table~\ref{tab:s_external}). AIDE and GeoCooker each complete five
full evaluations. AIDE reaches 73.26 AP by refining the IoU hinge
for elongated ships. GeoCooker reaches 75.03 AP using polygon IoU
in both assignment branches. RingMoClaw screens three candidates
in short trials and retains B0 without a full evaluation. Its
score therefore describes the model returned after screening.
Appendix~\ref{sec:s_external} lists the trials and stopping rules.

\subsection{Diagnostic Feedback and Research Trajectories}
\label{sec:gc_cases}

\paragraph{From diagnosis to a model change.}
Figure~\ref{fig:gc_case}(a) follows two recorded continuations
of equivalent parent predictions (73.14 AP, 24.78 AP$_{90}$).
The geometry-informed trajectory reads loss code and method cards,
then changes the angle-loss function. Critic review checks gradients
and loss scaling. The resulting K2 reaches 73.32 AP and
24.95 AP$_{90}$ and is retained. The alternative trajectory uses
Generalized Focal Loss (GFL)~\cite{app_li2020gfl} and detection-head code
to rebuild box regression; it reaches 58.12 AP, so its parent is retained.

\paragraph{Model quality and predicted effects.}
K2 raises development AP from 73.14 to 73.32, but target-group recall
decreases from 350/383 to 345/383, opposite to the predicted improvement.
Under Eq.~\eqref{eq:hypothesis_response}, the positive quality change
coexists with a negative EO feedback vote. GeoCooker retains K2 for its
quality and records the contradicted prediction as negative diagnostic
evidence. This case separates model improvement from the response
expected for the targeted object group.

\paragraph{Exploring alternatives.}
Figure~\ref{fig:gc_case}(b) traces the search across competing
model changes. The initial angle-supervision recipe improves
AP$_{90}$ from 22.31 to 24.78, with its branch prior updated
from 0.665 to 0.766.
GeoCooker then investigates angle-loss and sample-exposure
changes before revisiting the baseline to explore polygon matching.
Extending polygon matching produces the best retained model
(K5), while the exposure and auxiliary-angle alternatives fall
below their parents. These outcomes update branch values
while GeoCooker retains the strongest evaluated model.

\subsection{Extension to EO Segmentation}
\label{sec:gc_segmentation}

We extend GeoCooker to instance and semantic segmentation
on iSAID-512, derived from iSAID~\cite{zamir2019isaid}, using
YOLO26n-seg and YOLO26n-sem~\cite{jocher2026yolo26}, respectively.
Source images are split before $512\times512$ tiling, with
1,051 training, 111 development, and 458 final images.
Each task maintains its own research tree and evaluation metric.
Candidate recipes inherit their parents' program changes and
train from the task's common initialization for 40 epochs.

\begin{table}[t]
\centering
\caption{\textbf{GeoCooker on EO segmentation.}
Semantic results use mIoU (including valid background);
instance results use mask AP$_{50:95}$.
Scores are percentages; gains use unrounded values.}
\label{tab:gc_segmentation}
\small
\setlength{\tabcolsep}{3pt}
\renewcommand{\arraystretch}{1.15}
\begin{tabular*}{\columnwidth}{
@{\extracolsep{\fill}}lcrcr@{}}
\toprule
Task & Split & Baseline
& \cellcolor{gcresultbg}GeoCooker (Ours)
& $\Delta$ (pp) \\
\midrule
\multirow{2}{*}{Semantic}
& DEV   & 55.95
& \cellcolor{gcresultbg}\textbf{60.67}
& +4.72 \\
& Final & 50.27
& \cellcolor{gcresultbg}\textbf{55.91}
& +5.65 \\
\midrule
\multirow{2}{*}{Instance}
& DEV   & 30.82
& \cellcolor{gcresultbg}\textbf{31.10}
& +0.28 \\
& Final & 30.54
& \cellcolor{gcresultbg}\textbf{30.74}
& +0.20 \\
\bottomrule
\end{tabular*}
\end{table}
Table~\ref{tab:gc_segmentation} reports segmentation results.
GeoCooker selects a
boundary-weighted cross-entropy recipe that emphasizes
a $9\times9$ neighborhood of ground-truth boundaries.
After development selection, final mIoU rises from 50.27 to
\textbf{55.91} (+5.65 pp). Foreground mean IoU increases by
6.02 pp and boundary-subset mIoU by 3.47 pp, connecting the
returned model's gains to pixel-level segmentation quality.
For instance segmentation, GeoCooker selects a mask-aware
candidate-reranking recipe for small-object training cases,
improving development mask AP from 30.82 to \textbf{31.10}
(+0.28 pp). Final mask AP increases from 30.54 to
\textbf{30.74} (+0.20 pp).
A subsequent four-scale-head extension reaches 29.12 AP,
so the targeted reranking recipe is retained.
The reranking gate uses post-augmentation mask area.
Appendices~\ref{sec:s_metrics} and \ref{sec:s_boundary}--\ref{sec:s_rerank} detail evaluation and the recipes.
Across these tasks, recipes span geometric assignment,
category exposure, small-object candidate reranking, and
boundary-weighted supervision. GeoCooker adapts the location
and mechanism of each change to the observed EO bottleneck.

\subsection{Scope of the Comparisons}
The search trajectories and cost measurements come from HRSC.
The 73\% threshold measures how quickly a search clears a fixed target above B0.
It does not measure the cost of finding the best model. For example,
GeoCooker crosses the threshold at its first commitment and finds
its best model at the fifth. The DOTA and iSAID experiments evaluate
the selected recipes on other tasks, leaving the relative costs of
these search policies on those tasks open.

\section{Conclusion}
\label{sec:conclusion}

GeoCooker transforms EO bottlenecks into testable recipes and uses
experimental evidence to guide research decisions.
Its gain-aware EO-UCT combines measured model-quality gains
with prediction-matched diagnostic feedback to explore competing
recipes and retain the best evaluated model.
GeoCooker improves AP$_{50:95}$ on HRSC2016 by 4.94 pp and
mAP$_{50:95}$ on DOTA-v2.0 by 3.76 pp, while extending recipe
search to instance and semantic segmentation.
These results demonstrate experiment-grounded recipe search
for autonomous EO model development.
\section*{LLM Usage Statement}
OpenAI Codex and ChatGPT were used to assist with manuscript
translation, language polishing, and \LaTeX{} typesetting
throughout the manuscript.
GLM-5.3-Flash served as GeoCooker's Researcher and Critic for
recipe generation, review, and code implementation.
All experimental measurements were obtained from recorded model runs.
The authors take full responsibility for the manuscript, code,
and reported results.
\par

\clearpage
\begingroup\normalsize\setlength{\bibsep}{4pt plus 1pt minus 1pt}\fontencoding{T1}\selectfont

\endgroup

\clearpage
\appendix
\captionsetup{hypcap=false,skip=5pt}
\setcounter{dbltopnumber}{2}
\setlength{\textfloatsep}{12pt plus 2pt minus 2pt}
\setlength{\dbltextfloatsep}{12pt plus 2pt minus 2pt}
\twocolumn[{\centering\Large\bfseries GeoCooker: Gain-Aware Recipe Search for Remote Sensing Vision Models\par
\vspace{.4em}Supplementary Material\par\vspace{1em}}]
\section{GeoCooker implementation details}
\label{sec:s_impl}
\subsection{Research roles and execution}
The Researcher and independent Critic use separate GLM-5.3-Flash
sessions via CSTCloud's Uni-API in the main experiments, with low
reasoning effort and a limit of 8,192 output tokens. The Critic reviews
the proposed computation and predictions before a recipe enters the
menu. The Researcher implements the selected recipe, and the Controller
runs the fixed training and evaluation protocol. The role
instructions appear in Figs.~\ref{fig:s_researcher_prompt}
and~\ref{fig:s_critic_prompt}.

\subsection{Candidate priors and search parameters}
\label{sec:s_feedback_config}
A separate call using the Critic template assigns an integer score
$u_i\in\{1,\ldots,5\}$ to each accepted candidate $i$ in a menu
$\mathcal M$. The call receives the candidates, their scientific reviews,
and shared parent evidence. The initial prior is
\begin{equation}
 P_{0,i}=\frac{\exp(u_i)}{\sum_{j\in\mathcal M}\exp(u_j)}.
 \label{eq:s_prior}
\end{equation}
Applying this softmax at temperature one to scores $(5,4,3)$ gives the
initial priors $(0.665,0.245,0.090)$.

HRSC EO-UCT and PUCT use an exploration coefficient $c=0.01$,
with task quality on a $[0,1]$ scale. EO-UCT computes branch values
from gains relative to the baseline. Its implementation adds the common
baseline quality when computing selection scores and initializes an
unvisited edge with parent quality. This offset gives the same ranking
as the gain equation in the main paper. EO-UCT renormalizes priors over
available actions. At an unvisited parent, it selects the action with
the highest updated prior.

\paragraph{Feedback configurations.}
Full follows Eqs.~\eqref{eq:hypothesis_response}--\eqref{eq:eo_prior}. AP-only prior uses
the sign of the change in development AP from the parent,
$\operatorname{sgn}(\Delta q_o)$, as the vote for each eligible experiment
in the same evidence aggregation and prior update.
NoFeedback sets the historical evidence term to zero and renormalizes
initial priors over available actions. The ablation varies prior
feedback while holding the Critic, edge initialization, value backup,
and selection rules fixed. All three configurations use EO diagnostics
to propose recipes (Sec.~\ref{sec:s_discovery}).

\paragraph{Search baselines.}
PUCT initializes unvisited edges at zero, retains the original proposal
priors after masking unavailable branches, and uses no historical prior
updates.
Upper confidence bound tree search (UCT) uses the exploration term
$0.01\sqrt{\log(1+N)/n}$ for a visited edge, where $N$ is the parent visit
count and $n$ the edge visit count. It covers unvisited edges in menu
order. Figure~\ref{fig:gc_search} compares these complete search policies.

\subsection{EO diagnostics and feedback}
\label{sec:s_eo_diagnostics}
For Earth observation (EO) diagnostics on HRSC, the target group
contains objects with a short side of at least 16 pixels in the original
image and an aspect ratio of at least five. The development set
contains 383 target objects and 138 complementary objects. Group recall
uses confidence $\geq0.25$, polygon non-maximum suppression (NMS) at
intersection over union (IoU) 0.30, and strict polygon IoU $>0.75$ for a
match. This diagnostic is evaluated separately from average precision
(AP) at IoU 0.90, denoted AP$_{90}$.

The mechanism signature describes the proposed computation, affected
branches, and preserved dependencies. Review fixes the recorded
signature and predictions before execution. EO-UCT uses the signature
as an exact key to retrieve prior experiments with a measured change in
overall AP from their parent. An EO metric enters the feedback vote only
when its measured change is available and both records predict the same
direction. A change opposite to that prediction gives a negative vote.
Otherwise, the vote follows the sign of the overall AP change. Each
experiment contributes once per prior update.

\paragraph{Feedback in the recorded HRSC search.}
Across 13 tree-level decisions, 13 of 34 recorded recipe appearances
matched earlier diagnostic evidence by mechanism signature. Using
initial priors renormalized over the same available actions as the
reference, we find that historical feedback redistributed exploration
weight in four decisions.

\paragraph{Measured responses in the Full trajectory.}
K1 tests whether angle supervision improves strict localization.
AP and AP$_{90}$ rise by 0.812 and 2.466 percentage points, respectively,
and the branch prior rises from 0.6652 to 0.7662. K2 raises AP by 0.183
points and AP$_{90}$ by 0.167 points. Recall for the target group falls
from $350/383$ to $345/383$ against the predicted direction. GeoCooker
retains K2 at this stage based on its AP. For a candidate with the same
mechanism signature and predicted recall direction, the AP gain gives
AP-only prior a vote of $+1$ and the recall drop gives Full a vote of $-1$.

\subsection{Recipe inheritance and opportunity budgets}
Children inherit their parents' program changes and train from the
common initialization for the task. Each recipe admitted for
implementation and testing counts as one commitment.
Technical repairs of the same modification retain its commitment
identifier. Implementation failures count toward the budget. Valid
evaluations supply rewards based on model quality. Selection retains the best
development model among B0 and candidates with valid evaluations.

The HRSC component study compares the best development models within
six commitments (Sec.~\ref{sec:s_discovery}).
\section{Experimental protocol}
\label{sec:s_protocol}
\subsection{Source image splits and tiling}
We search for recipes on the development set and evaluate the selected
model on the reporting set. Table~\ref{tab:s_splits} lists the split by
source image for HRSC2016~\cite{liu2017hrsc}, DOTA-v2.0~\cite{ding2022dota}, and iSAID~\cite{zamir2019isaid}.
DOTA and iSAID are split before tiling.

\begin{table}[!ht]
\centering
\caption{Splits by source image. HRSC uses its official train/validation/test
split. DOTA and iSAID reporting use their original validation images.}
\label{tab:s_splits}
\small
\begin{tabular}{lrrr}
\toprule
Dataset & Train & Develop. & Reporting \\
\midrule
HRSC2016 & 436 & 181 & 453 \\
DOTA-v2.0 & 1,464 & 366 & 593 \\
iSAID-512 & 1,051 & 111 & 458 \\
\bottomrule
\end{tabular}
\end{table}

\paragraph{DOTA.}
The DOTA partitions contain 13,743 training, 10,408 development, and
7,122 reporting tiles. The five reference detectors use B0's tile lists
and all 18 class labels. Tiling uses
$1024\times1024$ windows at scale one with a nominal stride of 824 pixels
and 200 pixels of overlap. The last windows shift to the boundary
and can overlap more. Smaller images receive black padding on the right
and bottom. The index and loader retain the full grid, including empty tiles.

\paragraph{iSAID.}
To separate DOTA development imagery from iSAID training, we exclude
249 overlapping source images from the official iSAID training set.
The remaining 1,162 images yield 1,051 for training and 111 for
development. All 458 official validation images form the reporting set. Instance and semantic
segmentation share these source partitions and nonoverlapping
$512\times512$ tiles, yielding 29,978, 2,930, and 14,222 tiles,
respectively. We pad the image edges with zeros and retain empty tiles.

Instance training joins disconnected polygon components into a single
training contour. Evaluation masks are rasterized from the original
COCO polygons and encoded as run-length masks. We map the official RGB
semantic masks to integer class IDs, with 0 for background and 1--15
for foreground classes. Semantic mask padding uses ignore label 255
and is excluded from evaluation.

\subsection{Training configurations}
\paragraph{Training for recipe search.}
Within each task, B0 and GeoCooker candidates share the same pretrained
initialization and training schedule. They train for 40 epochs with
AdamW on eight Huawei Ascend NPUs, using a global batch size of 64, seed
42, and weight decay $5\times10^{-4}$. The learning rate warms up for
three epochs and decays to 0.01 of its initial value.
Table~\ref{tab:s_training} lists the input size, initial learning rate,
and precision by task.

\begin{table}[!ht]
\centering
\caption{GeoCooker training settings. Input denotes square input width in
pixels. Instance and semantic segmentation use separate models and trees.}
\label{tab:s_training}
\small
\begin{tabular}{lrrl}
\toprule
Task & Input & Initial LR & Precision \\
\midrule
HRSC detection & 1,024 & 0.000455 & BF16 \\
DOTA detection & 1,024 & 0.000455 & BF16 \\
iSAID instance & 512 & 0.000526 & FP32 \\
iSAID semantic & 512 & 0.000526 & FP32 \\
\bottomrule
\end{tabular}
\end{table}

Detection starts from YOLO26n-OBB~\cite{jocher2026yolo26}, with 280 optimizer updates on HRSC and
8,600 on DOTA. Instance and semantic segmentation start from
YOLO26n-seg and YOLO26n-sem. We select the model with the highest
development score for evaluation on the reporting set.

\paragraph{Reference detectors.}
Table~\ref{tab:gc_model_quality} places B0's performance in context with five
oriented detectors on HRSC and DOTA. These runs train for 40 epochs
with AdamW, weight decay 0.0005, seed 42, and a gradient
accumulation factor of one. The learning rate warms up linearly for 21
steps from 0.001 of its initial value, then decays linearly by epoch to
0.01 of that value. Training clips the gradient norm at 35 and flips
images horizontally with probability 0.5. The standard \texttt{OptimWrapper}
runs without mixed precision. Reporting uses checkpoints from epoch 40.

On HRSC, eight training processes each use a batch size of eight and
an initial learning rate of 0.000455. Oriented R-CNN, S$^2$A-Net,
Rotated RetinaNet, and FCOS-PSC use ResNet-50 backbones pretrained on
ImageNet, with feature pyramid networks. RTMDet-tiny uses a pretrained
CSPNeXt-P5 backbone with CSPNeXtPAFPN. Each detector keeps its
own prediction head and assignment rules. On DOTA,
the five detectors train on eight NPUs with $1024\times1024$ inputs,
resizing that preserves aspect ratio, and \texttt{deterministic=False}.
Table~\ref{tab:s_dota_detector_training} gives their batch sizes per NPU
and initial learning rates.

\begin{table}[!ht]
\centering
\caption{\textbf{Reference detector training on DOTA-v2.0.}
Batch size is per NPU; each method uses eight NPUs.}
\label{tab:s_dota_detector_training}
\small
\setlength{\tabcolsep}{4pt}
\begin{tabularx}{\columnwidth}{@{}Xrr@{}}
\toprule
Detector & Batch / NPU & Initial LR \\
\midrule
Oriented R-CNN & 16 & 0.000455 \\
S$^2$A-Net & 16 & 0.000455 \\
Rotated RetinaNet & 16 & 0.000455 \\
FCOS-PSC & 16 & 0.000455 \\
RTMDet-tiny & 16 & 0.000455 \\
\bottomrule
\end{tabularx}
\end{table}

\subsection{Evaluation and diagnostic metrics}
\label{sec:s_metrics}
\paragraph{Detection evaluation.}
We report oriented detection AP using polygon IoU thresholds from 0.50
to 0.95 in steps of 0.05. On DOTA, a match requires polygon IoU strictly
above the threshold, and AP integrates the continuous interpolated
precision envelope. The evaluator ignores predictions whose
best match has a nonzero difficult flag. DOTA averages AP over 18 classes,
using zero AP for classes absent from the ground truth. AP is in percent.
\mbox{Gains are in percentage points.}

\paragraph{Detection prediction and merging.}
For HRSC reporting, the reference detectors predict with batch size two,
confidence threshold 0.001, and at most 3,000 detections per image.
For DOTA reporting, the selected YOLO model uses batch size one and
a cap of 3,000 detections per tile. The reference detectors use batch
size one, confidence threshold 0.05, internal rotated NMS at IoU 0.99,
and at most 2,000 detections per tile. Oriented R-CNN also uses RPN NMS
at IoU 0.8. On DOTA, rotated boxes are expressed as quadrilaterals
in the coordinates of the source image. For each class, polygon NMS at
IoU 0.30 merges detections across tiles before the shared polygon IoU evaluation.

\paragraph{Segmentation evaluation.}
Instance segmentation uses COCO mask AP$_{50:95}$ with
\texttt{maxDets} values $[1,10,100]$. Prediction uses confidence 0.001,
NMS IoU 0.7, at most 300 detections, and masks at full resolution.

Semantic mIoU averages classes with nonzero union, including valid
background, from the confusion matrix accumulated over the evaluation
split. Foreground mIoU excludes background. The boundary subset covers
pixels on both sides of horizontal or vertical transitions between
valid labels in the ground truth. Training uses the expanded
$9\times9$ boundary neighborhood described in Sec.~\ref{sec:s_segmentation}.

\subsection{Device and token costs}
\label{sec:s_cost}
The device cost through the first commitment above the quality threshold is
\begin{equation}
 C_{\mathrm{NPUh}}=\sum_j d_jt_j/3600,
 \label{eq:s_cost}
\end{equation}
where $d_j$ is the number of NPUs occupied by job $j$ and $t_j$ is
its occupancy time in seconds. The sum uses settled occupancy records
for qualification checks, exponential moving average (EMA) checks,
training, and prediction. Figure~\ref{fig:gc_search}(b) compares
device costs to first exceed 73\% development AP on HRSC.
We use 73\% development AP as a common improvement reference, as it is
the next integer percentage level above B0 (72.33\%) and is exceeded
by all search policies compared in Figs.~\ref{fig:gc_search} and~\ref{fig:s_feedback_discovery}.

For Fig.~\ref{fig:s_feedback_discovery}, recorded tokens sum available
provider counts for inputs and outputs through the same commitment,
counting shared calls once.
\section{Detection recipes and research outcomes}
\label{sec:s_trajectories}
\subsection{Polygon IoU for assignment on HRSC}
\label{sec:s_polygon}
EO-UCT revisits B0 after exploring angle supervision and selects
exact polygon IoU for one-to-many matching (K4) ahead of image
resampling (Fig.~\ref{fig:gc_case}(b)). K4 raises development
AP$_{50:95}$ from 72.33 to 73.64 and AP$_{90}$ from 22.31 to 24.67.
At the next decision, feedback raises the matching prior from
0.731 to 0.818 over the same eligible root branches.

The Researcher proposes replacing ProbIoU with exact polygon IoU
in one-to-one training matching. At K4, the extension (K5) has
the higher initial prior, so EO-UCT tests it before the auxiliary
angle-loss recipe. AP$_{90}$ rises as predicted from 24.67 to 24.83.
\mbox{GeoCooker} retains K5 for its highest development AP of 75.03
\mbox{(a gain of 1.39 points over K4)}.

The alignment score is $p^{0.5}I^6$, where $p$ is class probability
and $I$ is polygon IoU. The one-to-many pool stays at ten. One-to-one
matching starts with up to seven candidates and keeps at most one
per target. Box regression still uses ProbIoU. On the reporting set,
K5 reaches 74.88 AP$_{50:95}$, improving on B0 by 4.94 points.

\subsection{Discovery timing and component analysis}
\label{sec:s_discovery}
\paragraph{Component configurations.}
The variants in Table~\ref{tab:gc_ablation} independently generate recipes
from B0 with up to six commitments, using the same training and
evaluation protocol. For recipe formation, removing EO group diagnostics
withholds recall by geometry group throughout search while retaining
aggregate AP, AP$_{90}$, and training measurements. Removing external
knowledge excludes the mechanism cards and their index while preserving
access to parent source code, diagnostics, and tools (Sec.~\ref{sec:s_prompts}).

For experiment allocation, sequential search explores recipes from the
current best model. Removing independent Critic review bypasses
scientific review while retaining separate candidate scoring and the
common validity and execution checks. NoFeedback disables historical
prior updates while preserving initial proposal preferences and
updates to branch values (Sec.~\ref{sec:s_feedback_config}).

\paragraph{Feedback ablation.}
Table~\ref{tab:gc_ablation} reports the six-commitment comparison.
Full and AP-only prior reach 73.14 AP with the same angle loss
recipe (F1/G2). AP-only prior varies the ProbIoU exponent in the
box-regression residual (G1, G4, G5), retaining G4 at 73.22 AP
(Table~\ref{tab:s_hrsc_path}).

\paragraph{Greedy LLM.}
To test direct iteration (Fig.~\ref{fig:eoquest_motivation}(b)), a single LLM
proposes one recipe per commitment using the current best model's
source code and development AP. A candidate replaces the current
model only if it improves AP. Full and Greedy LLM use GLM-5.3-Flash,
the same B0, and the common HRSC training and evaluation protocol.
Across eight commitments, Greedy LLM focuses on positive sample
assignment. L8 keeps ProbIoU matching, conflict resolution, and the
one-to-many pool of 13. It lowers the final one-to-one cap from three
to two positives per target and reaches 73.51 AP. Full tests angle supervision, image
resampling, and matching geometry, returning F5 at 75.03 AP.
Full first exceeds 73\% AP at F1 with 3.29 recorded NPUh.
Greedy LLM does so at L8 with 15.76 recorded NPUh
(Fig.~\ref{fig:s_feedback_discovery}).

\paragraph{Candidate and retained models.}
Table~\ref{tab:s_hrsc_path} distinguishes the AP of each new model
from the best AP so far. At F3, oversampling images of elongated
ships lowers candidate AP to 46.02. GeoCooker retains F2 at 73.32 AP
and returns to B0 to test polygon matching at F4. The next change
extends matching to the one-to-one branch. F5 reaches 75.03 AP
and remains the best model through F8.

\begin{table}[!t]
\centering
\caption{\textbf{HRSC recipe trajectories.}
All runs start from B0 (F0, G0, L0). F1--F8 correspond to K1--K8
in the main paper. \mbox{L1--L8} record the eight Greedy LLM commitments.
Best AP is the running maximum from B0 in development AP$_{50:95}$ (\%).}
\label{tab:s_hrsc_path}
\renewcommand{\arraystretch}{1.14}
\small
\setlength{\tabcolsep}{2pt}
\begin{tabularx}{\columnwidth}{@{}ll>{\raggedright\arraybackslash}Xrr@{}}
\toprule
Node & Parent & Recipe modification & \shortstack[r]{Candidate\\AP} & \shortstack[r]{Best\\AP} \\
\midrule
B0 & --- & YOLO26n-OBB baseline & 72.33 & 72.33 \\
\midrule
\multicolumn{5}{@{}l}{\textbf{Full}} \\
F1 & B0 & Drop angle loss aspect downweighting & 73.14 & 73.14 \\
F2 & F1 & Use a wrapped absolute angle residual & 73.32 & 73.32 \\
F3 & F1 & Oversample images with elongated ships & 46.02 & 73.32 \\
F4 & B0 & Use exact polygon IoU for \mbox{one-to-many matching} & 73.64 & 73.64 \\
\rowcolor{gcresultbg}F5 & F4 & Use exact polygon IoU for \mbox{one-to-one matching} & \textbf{75.03} & \textbf{75.03} \\
F6 & F4 & Drop aspect ratio downweighting in the one-to-many angle loss & 72.55 & 75.03 \\
F7 & B0 & Resample images with \mbox{small or elongated ships} & 70.54 & 75.03 \\
F8 & F7 & Angle downweighting $\lambda$: $3\to6$ & 73.35 & 75.03 \\
\midrule
\multicolumn{5}{@{}l}{\textbf{AP-only prior}} \\
G1 & B0 & Box-regression residual $1-\mathrm{ProbIoU}^{3}$ & 72.30 & 72.33 \\
G2 & B0 & Drop angle loss aspect downweighting & 73.14 & 73.14 \\
G3 & G2 & Use $\sin(2|\Delta\theta|)$ for the angle residual & 72.21 & 73.14 \\
\rowcolor{gcresultbg}G4 & G2 & Box-regression residual $1-\mathrm{ProbIoU}^{2}$ & \textbf{73.22} & \textbf{73.22} \\
G5 & G2 & Box-regression residual $1-\mathrm{ProbIoU}^{2.5}$ & 73.18 & 73.22 \\
G6 & G4 & Local L1 gain 1.5 to 3.0 in both branches & 73.12 & 73.22 \\
G7 & G4 & Restore aspect ratio downweighting in one-to-one angle loss ($\lambda=6$) & 73.05 & 73.22 \\
G8 & G4 & Reduce ProbIoU exponent in \mbox{one-to-one matching ($6\to4$)} & 73.20 & 73.22 \\
\midrule
\multicolumn{5}{@{}l}{\textbf{Greedy LLM}} \\
L1 & B0 & One-to-many pool $10\to13$ & 72.75 & 72.75 \\
L2 & L1 & One-to-many pool $13\to16$ & 72.21 & 72.75 \\
L3 & L1 & Relax duplicate-vote filtering (pool 13) & 72.75 & 72.75 \\
L4 & L1 & One-to-many pool $13\to14$ & 72.67 & 72.75 \\
L5 & L1 & One-to-one positive cap $1\to3$ & 72.93 & 72.93 \\
L6 & L5 & One-to-one positive cap $3\to5$ & 72.58 & 72.93 \\
L7 & L5 & One-to-one positive cap $3\to4$ & 72.65 & 72.93 \\
\rowcolor{gcresultbg}L8 & L5 & One-to-one positive cap $3\to2$ & \textbf{73.51} & \textbf{73.51} \\
\bottomrule
\end{tabularx}
\end{table}

\subsection{Resampling by category on DOTA}
\label{sec:s_resampling}
On DOTA, training exposure offers a different route to improvement.
Early diagnostics reveal that container cranes and helipads appear in
only 11 and 4 training source images, respectively. The selected recipe
reallocates training slots to tiles containing container cranes,
airports, and helipads with nominal multiplicities of 6, 2, and 10.
A tile with multiple target classes takes the largest multiplicity.

Let $n$ be the original number of epoch slots and $m_i$ the nominal
multiplicity of tile $i$. Extra slots are capped at $b=\lfloor0.25n\rfloor$.
When $\sum_i(m_i-1)>0$, we set
\begin{equation}
 \alpha=\min\!\left(1,\frac{b}{\sum_i(m_i-1)}\right),
 \qquad t_i=1+\alpha(m_i-1).
 \label{eq:s_exposure}
\end{equation}
The largest remainder method converts the scaled targets to integer
counts. The recipe removes empty tiles first to free slots for the target
classes, then subsamples ordinary tiles using a fixed seed.
This reallocation preserves the epoch length and optimizer update count
at the original budget. A shared selection index keeps images and
labels aligned.

On the 593 reporting images, resampling improves mean AP$_{50:95}$ from
38.98 to 42.74 and mean AP$_{50}$ from 64.38 to 68.68
(Table~\ref{tab:s_dota_classes}). Helipad AP$_{50:95}$ rises from 0 to
45.00, contributing 2.50 points to the mean across 18 classes. The other 17
classes gain about 1.33 points on average. Airport AP$_{50}$ rises from 57.67 to 69.60, while
container crane AP$_{50}$ falls from 3.75 to 0.12.

\clearpage
\begin{table}[!t]
\centering
\caption{DOTA-v2.0 AP (\%) by category for GeoCooker on all 593
reporting images.}
\label{tab:s_dota_classes}
\renewcommand{\arraystretch}{1.25}
\small
\begin{tabular}{lrr}
\toprule
Category & AP$_{50}$ & AP$_{50:95}$ \\
\midrule
Plane & 96.98 & 73.04 \\
Baseball diamond & 74.01 & 41.88 \\
Bridge & 52.51 & 20.88 \\
Ground track field & 71.09 & 45.06 \\
Small vehicle & 82.24 & 42.88 \\
Large vehicle & 82.92 & 53.61 \\
Ship & 92.90 & 57.27 \\
Tennis court & 94.50 & 85.89 \\
Basketball court & 67.11 & 53.37 \\
Storage tank & 82.97 & 55.26 \\
Soccer ball field & 61.01 & 44.00 \\
Roundabout & 64.88 & 39.16 \\
Harbor & 75.76 & 40.00 \\
Swimming pool & 69.24 & 26.91 \\
Helicopter & 48.44 & 21.00 \\
Container crane & 0.12 & 0.03 \\
Airport & 69.60 & 24.11 \\
Helipad & 50.00 & 45.00 \\
\midrule
\rowcolor{gcresultbg}\textbf{Mean} & \textbf{68.68} & \textbf{42.74} \\
\bottomrule
\end{tabular}
\end{table}

\raggedbottom
\subsection{Model discovery with adapted workflows}
\label{sec:s_external}
We instantiate AIDE and RingMoClaw~\cite{aide,ringmoclaw}
on HRSC with a shared B0. Table~\ref{tab:s_external} shows the models
returned by the workflows.

AIDE starts with three drafts and uses debugging and improvement stages.
All five candidates train for 40 epochs and undergo development evaluation
under the common protocol. Its best recipe refines the IoU hinge for elongated ships.
GeoCooker's five evaluations identify a different
localization mechanism that uses exact polygon IoU in both assignment
branches (Sec.~\ref{sec:s_trajectories}).

RingMoClaw uses review across roles and short trials for assignment and
regression recipes. Each trial stops at 300 seconds or 40 epochs,
whichever comes first. Three trials end at screening. The next proposal
stops at review before commitment, and the workflow retains B0.
Table~\ref{tab:s_adapted_recipes} lists the recipes and their
measured scores by evaluation stage.

\begin{table}[!ht]
\centering
\caption{\textbf{Recipes evaluated by AIDE and RingMoClaw on HRSC.}
The AIDE panel reports DEV AP after full training. The RingMoClaw panel
reports DEV AP after short trials. Both use AP$_{50:95}$ (\%).}
\label{tab:s_adapted_recipes}
\small\renewcommand{\arraystretch}{1.25}
\setlength{\tabcolsep}{2.5pt}
\begin{tabularx}{\columnwidth}{@{}ll>{\raggedright\arraybackslash}Xr@{}}
\toprule
\multicolumn{4}{@{}l}{\textbf{AIDE, full evaluations}} \\
Node & Parent & Recipe modification & AP \\
\midrule
K1 & B0 & Strict-IoU hinge and angle loss \mbox{for elongated ships} & 73.11 \\
K2 & B0 & K1 recipe structure, trained independently & 73.11 \\
K3 & B0 & Add assignment inspired by ATSS & 72.49 \\
\rowcolor{gcresultbg}K4 & K1 & Hinge target 0.96, gate 0.85, gain 8 & \textbf{73.26} \\
K5 & K4 & Hinge target 0.98, gate 0.85, gain 12 & 72.16 \\
\midrule
\multicolumn{4}{@{}l}{\textbf{RingMoClaw, short trials}} \\
Node & \shortstack{Training\\steps} & Recipe modification & AP \\
\midrule
K1 & 162 & One-to-many TAL top-$k$ from 10 to 6 & 71.48 \\
K2 & 184 & Enable DFL with \texttt{reg\_max} from 1 to 16 & 17.74 \\
K3 & 141 & One-to-many TAL $\beta$ from 6 to 10 & 71.03 \\
\bottomrule
\end{tabularx}
\end{table}
\section{Qualitative detection results}
\label{sec:s_detection}
\begin{figure*}[t]
\centering
\begin{minipage}[t]{\columnwidth}
\vspace{0pt}
\centering
\includegraphics[width=.98\linewidth,page=1]{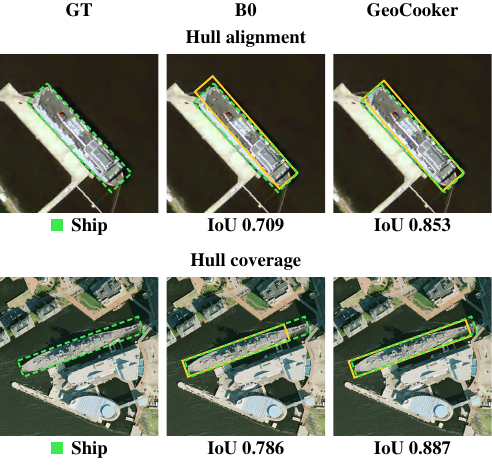}
\caption{\textbf{Ship localization on HRSC reporting images.}
Both models detect the same ship in each crop. GeoCooker (K5) fits the
annotated sides more closely in the first example and covers more of
the annotated hull length in the second.}
\label{fig:s_detection}
\end{minipage}\hfill
\begin{minipage}[t]{\columnwidth}
\vspace{0pt}
\centering
\includegraphics[width=.98\linewidth,page=2]{qualitative_panels.pdf}
\caption{\textbf{Target categories on DOTA reporting images.}
GeoCooker detects the helipad unmatched by B0 and aligns the airport box
more closely with its annotation. Each row shows one target class
after merging predictions per source image (Sec.~\ref{sec:s_protocol}).}
\label{fig:s_dota_detection}
\end{minipage}
\end{figure*}

Figures~\ref{fig:s_detection} and~\ref{fig:s_dota_detection} compare B0 and
GeoCooker on the same reporting crops. Green dashes mark ground truth (GT).
Solid yellow outlines show predictions with confidence $\geq0.30$.
Labels give polygon IoU $>0.50$ for matches by class.

For the two HRSC ships, polygon IoU increases from 0.709 to 0.853
and from 0.786 to 0.887. On DOTA, the airport match improves from
0.589 to 0.815, while only GeoCooker matches the helipad.
\newcommand{\appsegmentationfigure}{%
  \noindent
  \begin{minipage}[t]{\dimexpr(\textwidth-\columnsep)/2\relax}
    \centering
    \includegraphics[width=.98\linewidth,page=3,trim=0bp 118bp 0bp 0bp,clip]{qualitative_panels.pdf}
  \end{minipage}\hfill
  \begin{minipage}[t]{\dimexpr(\textwidth-\columnsep)/2\relax}
    \centering
    \includegraphics[width=.98\linewidth,page=3,trim=0bp 0bp 0bp 118bp,clip]{qualitative_panels.pdf}
  \end{minipage}
  \captionof{figure}{\textbf{iSAID-512 reporting examples.}
  Left, instance matches at mask IoU $\geq0.50$, with the recovered
  roundabout circled. Right, semantic mask IoU for the roundabout class in the crop.}
\label{fig:s_segmentation}
}

\section{Extension to EO segmentation}
\label{sec:s_segmentation}
Development diagnostics guide two different segmentation recipes on
iSAID-512 (Table~\ref{tab:s_segmentation_discovery} and
Fig.~\ref{fig:s_segmentation}).

\paragraph{Semantic segmentation.}
Boundary weighting raises development mIoU from 31.13 to 33.40 on the
boundary subset and from 55.95 to 60.67 overall. Adding Lovász-softmax
yields 56.77 overall, so the search retains boundary weighting.
Reporting mIoU rises from 50.27 to 55.91 ($+5.65$ points before rounding).
Foreground mIoU gains 6.02 points and mIoU on the boundary subset gains 3.47.

\paragraph{Instance segmentation.}
With mask-aware reranking, overall development mask AP$_{50:95}$ rises from 30.82 to 31.10
and COCO small-object mask AP from 17.14 to 17.69. A subsequent
four-scale head extension scores 29.12 overall, so GeoCooker retains
reranking. Reporting mask AP rises from 30.54 to 30.74.

In the crop in Fig.~\ref{fig:s_segmentation}, B0 matches one of the
two roundabouts and GeoCooker matches both. For the same crop,
semantic IoU for the roundabout class increases from 0.415 to 0.944.

\begin{figure*}[!t]
\appsegmentationfigure
\end{figure*}
\newpage
\begin{appinlinefigure}
\captionof{table}{\textbf{Recipe discovery on iSAID-512.}
Full DEV counts \mbox{candidates} with valid evaluations after 40 training epochs.
Instance counts are cumulative across search continuations.}
\label{tab:s_segmentation_discovery}
\footnotesize
\setlength{\tabcolsep}{2pt}
\begin{tabularx}{\linewidth}{@{}l>{\hsize=.83\hsize\linewidth=\hsize\raggedright\arraybackslash}X>{\hsize=1.17\hsize\linewidth=\hsize\raggedright\arraybackslash}Xcc@{}}
\toprule
Task & Diagnostic focus & Returned recipe & Commits & \shortstack{Full\\DEV} \\
\midrule
Semantic & Boundary mIoU & Boundary-weighted CE & 3 & 3 \\
Instance & \mbox{Mask AP (small)} & Mask-aware reranking & 7 & 7 \\
\bottomrule
\end{tabularx}
\end{appinlinefigure}

\begingroup
\setlength{\abovedisplayskip}{3pt}
\setlength{\belowdisplayskip}{3pt}
\subsection{Boundary-weighted semantic supervision}
\label{sec:s_boundary}
B0's development mIoU is 31.13 at class boundaries and 58.57 elsewhere.
GeoCooker weights class transitions by marking both sides of horizontal
or vertical changes in valid labels and expanding the mask with
$9\times9$ max pooling. The indicator $B_i$ sets $w_i=1+4B_i$.
For valid pixels $\mathcal V$ and pixel loss $\ell_i$, the main and
auxiliary cross-entropy each use
\begin{equation}
 L_{\mathrm{CE}}=
 \frac{\sum_{i\in\mathcal V}w_i\ell_i}
 {\max\!\left(\sum_{i\in\mathcal V}w_i,1\right)}.
 \label{eq:s_boundary_loss}
\end{equation}
The recipe retains the Dice loss. 

\subsection{Mask-aware candidate reranking}
\label{sec:s_rerank}
For small objects, B0's weakest group at 17.14 development mask AP,
GeoCooker reranks one-to-one candidates by mask overlap. Assignment
starts with seven candidates and keeps one. Reranking requires at
least two candidates after conflict resolution and an augmented mask
of at most 1,024 pixels.
\begin{equation}
 \rho_j=p_{\mathrm{cls},j}^{0.5} I_{\mathrm{mask},j}^{6},
 \label{eq:s_mask_rank}
\end{equation}
Here $p_{\mathrm{cls},j}$ is class probability and $I_{\mathrm{mask},j}$
is soft mask IoU with ground truth. Assignment detaches both inputs.
Each cell of the $128\times128$ mask grid represents 16 input pixels.
Ties within $10^{-12}$, zero overlap for all candidates, and larger masks
retain the parent assignment.
\par\endgroup
\begin{SaveVerbatim}{gcresearcher}
## Role
You are the Researcher. Improve an EO model through testable recipe changes.
## Diagnose the parent model
1. Read task scores, available EO group errors and training feedback.
   Identify a bottleneck and cite the observations that support it.
2. Retrieve relevant method cards and inspect the exact source functions.
   Explain how the borrowed mechanism could address the observed error.
## Propose a testable recipe
3. Compare distinct mechanisms when the evidence supports alternatives.
4. Specify the model edit, its mechanism and the expected metric changes.
   State the result that would refute the hypothesis.
5. Distinguish observed facts from predictions. Cite evidence and code.
## Implement the selected recipe
6. Work from the parent state and recipe selected by the Controller.
   Edit the code, run checks and repair concrete errors in the same task.
7. Submit the experiment to the Controller for training and fixed evaluation.
## Learn from measured feedback
8. Compare the measured quality and EO diagnostics with the prediction.
   Explain what changed, what remains unresolved and the next useful edit.
## Return
Proposal: bottleneck, evidence, model edit, mechanism and predicted effects.
Follow-up: measured response, interpretation and a successor recipe or stop.
\end{SaveVerbatim}
\begin{SaveVerbatim}{gccritic}
## Role
You are the Critic in an independent session. Review the scientific case.
## Before the experiment
1. Check whether the proposed recipe addresses an observed EO bottleneck.
   Trace its supporting claims to the available evidence.
2. Inspect the changed computation and the relevant source functions.
   Compare it with the parent model and earlier recipes.
3. Review the predicted metric changes and the falsification condition.
   Consider competing explanations and possible side effects.
4. Specify the smallest check or revision needed to resolve a concern.
## After the experiment
5. Compare the measured response with the prediction and affected EO groups.
   Use the task's overall quality metric to assess model improvement.
6. Identify supported claims, contradicted claims and unresolved questions.
   Recommend the next useful revision or evidence to collect.
## Return
Decision: accept / revise / needs_evidence / reject.
Support: evidence references, specific issues and the minimum required check.
## Handoff to search
Acceptance admits a recipe to the candidate frontier.
The Controller selects which recipe to execute.
Candidate scoring uses the Critic template in a separate call.
The workflow page describes how those scores initialize the search prior.
\end{SaveVerbatim}
\begin{SaveVerbatim}{gcscoring}
## Candidate scoring stage
Session: Critic template, separate call.
Input: accepted candidate recipes,
their reviews and shared parent evidence.
1. Compare relative research potential
   using the available scientific facts.
2. Give each candidate an integer score
   from 1 to 5 and a short rationale.
3. State uncertainty. Ease of coding
   alone does not establish research value.
Output: proposal_id, score, rationale.
## Controller calculation
Normalize scores within the same menu:
P0 = softmax(scores), temperature = 1.
EO-UCT selects from the legal frontier.
Tools implement, check, train and evaluate
the selected recipe.
Measured quality supplies the reward.
Applicable feedback adjusts priorities.
## Role boundary
Researcher proposes and implements.
Critic reviews; the Controller selects.
\end{SaveVerbatim}
\begin{SaveVerbatim}{gctools}
## Read evidence and source
evidence_read(reference)
  Metrics, EO groups and method cards
knowledge_search(query)
  Retrieve entries from the knowledge pool
read(path, start, end) / search(query)
  Inspect functions and their callers
## Record scientific decisions
list_candidates()
  Read proposals and scientific reviews
submit_proposal(proposal)
  Record the recipe and predicted effects
submit_review(id, verdict, issues, check)
  Record the independent scientific review
## Implement the chosen edge
begin_or_resume(edge_id)
  Continue the selected research task
patch(...) / cpu_test(registered_check)
  Edit and check the implementation
## Execute through the controller
experiment_submit(edge_id)
experiment_query(edge_id)
  Submit an experiment and read its status
Interfaces are available by role and stage.
\end{SaveVerbatim}
\definecolor{gcappendixgray}{HTML}{F5F5F5}
\newcommand{\appinstruction}[1]{%
  \begingroup
  \setlength{\fboxsep}{5pt}%
  \setlength{\fboxrule}{.4pt}%
  \fcolorbox{black}{gcappendixgray}{\begin{minipage}{\dimexpr\linewidth-2\fboxsep-2\fboxrule\relax}
    \small
    \raggedright
    \setlength{\parindent}{0pt}%
    #1
  \end{minipage}}%
  \endgroup
}

\appwidepage{
\captionsetup{skip=3pt}
\section{Role instructions and research knowledge}
\label{sec:s_prompts}

\centering
\begin{minipage}{.96\textwidth}
\fvset{frame=single,bgcolor=gcappendixgray,bgcolorpadding=3pt,curlyquotes=true}
\UseVerbatim[fontsize=\fontsize{9}{10.3}\selectfont]{gcresearcher}
\captionof{figure}{\textbf{Researcher role instructions.} Diagnose the parent,
propose and implement a recipe, and interpret feedback.}
\label{fig:s_researcher_prompt}
\par\smallskip
\UseVerbatim[fontsize=\fontsize{9}{10.3}\selectfont]{gccritic}
\captionof{figure}{\textbf{Critic role instructions.} Review connects the proposed
computation and predicted response to the available evidence.}
\label{fig:s_critic_prompt}
\end{minipage}
\par\raggedright
\subsection{Candidate scoring and execution}
A separate Critic call scores accepted recipes against the same parent
evidence to initialize the menu prior (Eq.~\ref{eq:s_prior}). The Controller
runs the selected recipe and returns the measurements for interpretation
(Fig.~\ref{fig:s_tools}).
}

\appwidepage{
\centering
\fvset{frame=single,bgcolor=gcappendixgray,bgcolorpadding=3pt,curlyquotes=true,fontsize=\fontsize{8.6}{13}\selectfont}
\begin{minipage}[t]{.48\textwidth}
\UseVerbatim{gcscoring}
\end{minipage}\hfill
\begin{minipage}[t]{.48\textwidth}
\UseVerbatim{gctools}
\end{minipage}
\captionof{figure}{\textbf{Candidate scoring and research workflow.}
Left, scoring instructions and role boundaries. Right, tools available at each stage.}
\label{fig:s_tools}
}

\subsection{Mechanism cards}
The HRSC pool includes the cards in Fig.~\ref{fig:s_cards} plus
FPN~\cite{app_lin2017fpn} and TOOD~\cite{app_feng2021tood}.

In the search from K1, the Researcher consults ATSS and GFL while
comparing assignment and supervision mechanisms.
Inspecting
\texttt{v8OBBLoss.}\allowbreak\texttt{calculate\_angle\_loss} shows
that the squared sine penalty has a small gradient near zero angle error.
The Researcher predicts that a wrapped absolute error will raise AP$_{90}$.
K2 applies it to both branches and raises AP$_{90}$ from 24.78 to 24.95.
See Sec.~\ref{sec:s_eo_diagnostics} for group recall.

The DOTA design references cover scale and context (PKINet~\cite{app_cai2024pkinet}),
angle alignment~\cite{app_gu2026fourier}, and error analysis (TIDE~\cite{tide}).

The instance pool covers mask prototypes (YOLACT~\cite{app_bolya2019yolact}),
mask detail (Mask R-CNN~\cite{app_he2017maskrcnn}), class balance (Focal Loss~\cite{lin2017retinanet}),
scale (FPN), and assignment for neighboring instances.
CenterMask~\cite{app_lee2020centermask} provides a related example of spatial attention for instance masks.
\newpage
The semantic pool covers scale (FPN), decoder detail (U-Net~\cite{app_ronneberger2015unet}),
class balance (Focal Loss), context (DeepLabv3~\cite{app_chen2017deeplabv3}), and
the Ultralytics label specification~\cite{app_ultralyticssemantic}.

\begin{appinlinefigure}
\appinstruction{%
\renewcommand{\arraystretch}{1.22}\setlength{\tabcolsep}{3pt}%
\begin{tabularx}{\linewidth}{@{}l>{\hsize=1.1\hsize\linewidth=\hsize\raggedright\arraybackslash}X>{\hsize=.9\hsize\linewidth=\hsize\raggedright\arraybackslash}X@{}}
\toprule
\textbf{Card} & \textbf{Mechanism} & \textbf{Research use} \\
\midrule
ATSS~\cite{app_zhang2020atss} & Adaptive positive selection & Check high-IoU pairs. \\
FaPN~\cite{app_huang2021fapn} & Align features \mbox{across scales} & Check geometry for small or rotated targets. \\
GFL~\cite{app_li2020gfl} & Quality-aware class scores and box distributions & Inspect box loss. \\
YOLOX~\cite{app_ge2021yolox} & Mosaic and MixUp exposure & Sample rare classes. \\
\bottomrule
\end{tabularx}}
\captionof{figure}{\textbf{Examples from the HRSC mechanism cards.}}
\label{fig:s_cards}
\end{appinlinefigure}
\end{document}